%% file: main.tex
\providecommand{\paperroot}{./}
\documentclass[11pt,a4paper]{article}
\usepackage[margin=25mm]{geometry}
\usepackage[T1]{fontenc}
\usepackage[utf8]{inputenc}
\usepackage{lmodern}
\usepackage{amsmath,amssymb,amsthm}
\usepackage{booktabs,array,tabularx,longtable}
\usepackage{graphicx}
\usepackage{tikz}
\usepackage{microtype}
\usepackage[numbers,sort&compress]{natbib}
\usepackage[hidelinks,hypertexnames=false]{hyperref}
\usepackage{url}
\usepackage{float}
\graphicspath{{\paperroot figures/}}
\newcommand{\R}{\mathcal{R}}

\newcommand{\artifact}[1]{\path{#1}}

\newtheorem{proposition}{Proposition}
\title{Diffusion-Conditioned QUBO Refinement for Capacitated Vehicle Routing}
\author{
Merve Rumelli\textsuperscript{$\dagger$}
\and Hassan Khalifa
\and Mustafa Mert Özyılmaz\textsuperscript{$\dagger$}
}
\date{20 October 2026}
\begin{document}
\maketitle
\begin{center}
\small\textsuperscript{$\dagger$} Sorbonne Université, Faculty of Science and Engineering, Paris, France
\end{center}
\begin{abstract}
Capacitated vehicle routing asks how to serve customers when each vehicle
has a limit on how much it can carry. We test whether a diffusion model's
predictions about which customers belong on the same route can help improve
two routes at a time. We turn the predicted probabilities into a quadratic
unconstrained binary optimization (QUBO) model: a score over yes-or-no
assignment choices that favors placing likely route-mates together. We
derive a penalty bound that ensures every minimum-score assignment obeys
the vehicle-capacity limits, provided demands and capacities are integers
and a feasible assignment exists. A solver proposes assignments; a repair
step handles capacity violations, fixed rules rebuild the routes, and a
proposed change is accepted only if it lowers the actual travel cost.

We evaluate the proposed framework through exhaustive enumeration,
alternative prediction inputs, and classical optimization benchmarks.
On 96 two-route neighborhoods from 24 development instances, diffusion
guidance improves the agreement between QUBO scores and reconstructed
travel costs, increasing the Spearman rank correlation from 0.367 to
0.410 (95\% confidence interval for the increase: $[0.022, 0.068]$).
The proportion of neighborhoods in which the four lowest-energy
assignments include the best reconstructed solution also increases
from 75.00\% to 79.17\%.

On 96 independent instances, the proposed refinement method improves
the initial neural solution on 89 instances. Compared with otherwise
identical refinement without the learned bias, it reduces the average
reference gap by 0.131 percentage points, although this additional
improvement remains statistically inconclusive. These findings
establish an interpretable connection between diffusion-based learning
and QUBO optimization, demonstrating the potential of learned structural
information to improve local assignment ranking while identifying the
remaining challenges in translating these gains into final routing
performance.
\end{abstract}

\input{\paperroot sections/01_introduction.tex}

\input{\paperroot sections/02_related_work.tex}
\input{\paperroot sections/03_problem_and_baseline.tex}
\input{\paperroot sections/04_qubo_method.tex}
\input{\paperroot sections/05_refinement_framework.tex}
\input{\paperroot sections/05_experimental_design.tex}
\input{\paperroot sections/06_results.tex}

\input{\paperroot sections/07_discussion.tex}

\input{\paperroot sections/08_conclusion.tex}

\section*{Code and Reproducibility}
Section~\ref{sec:experiments} describes the evaluation protocol, and
Appendix~\ref{app:frozen-neural} gives the model configurations.
The two-route exchange QUBO and diffusion bias are implemented in
commit \href{https://github.com/mrvrumelli/VRP-Diffusion-Quantum-Refinement-Project/tree/3c0cb684546ee5e048f6f7e273c556f31bf50c20}{\texttt{3c0cb68}}
of the public repository at\\
\url{https://github.com/mrvrumelli/VRP-Diffusion-Quantum-Refinement-Project}.

\section*{Acknowledgements}
We thank Dr.~Pawe{\l} Gora for supporting this research through his
research group, \emph{Solving Vehicle Routing Problems with Quantum Annealing}.

\bibliographystyle{plainnat}
\bibliography{\paperroot references}
\appendix

\input{\paperroot appendix/01_algebra_and_model.tex}
\input{\paperroot appendix/appendix_neural_prior_revised.tex}
\input{\paperroot appendix/appendix_qubo_support_revised.tex}
\input{\paperroot appendix/02_secondary_results.tex}
\end{document}

%% file: sections/01_introduction.tex
\section{Introduction}
\label{sec:intro}
Learning-based routing methods can estimate which customers are likely to
share a vehicle. On the other hand, improving a route plan requires a way to score
specific changes. We study how predictions from a diffusion model can
guide small changes that move customers between two routes. We represent
these choices with a quadratic unconstrained binary optimization (QUBO)
model: each choice is represented by a yes-or-no variable, and the score
includes terms for pairs of choices. A solver proposes assignments; the
workflow checks capacity limits, turns assignments into ordered routes,
and accepts a change only when it lowers actual travel cost. We evaluate the formulation through exact local enumeration, simulated
annealing, and classical routing benchmarks.

Constraints Matrix Diffusion (CMD) predicts which customers belong
together and uses these predictions when building routes~\cite{wang2026cmd}.
We ask whether the same information can also guide changes after initial
routes have been built. We select customers that may move between two
routes, while the remaining customers stay on their original routes. The
model's pair probabilities guide which assignments it prefers, but the
probabilities are fixed inputs; the assignments are the decisions. Extra
yes-or-no variables represent unused vehicle capacity, and a penalty in
the score discourages assignments that exceed capacity.

The prediction-based score, the capacity penalty, and the route-building
rule play different roles. The score ranks possible assignments, while
the route-building rule decides the order in which customers are visited
and therefore the actual travel cost. These rankings can differ: the
estimated cost of moving one customer may not predict the effect of moving
several customers together, and changing visit order can also change the
cost. Repairing capacity violations and choosing among rebuilt routes
also affect the result. We evaluate these steps separately because they
are substantive parts of the method, not interchangeable with minimizing
the QUBO score.

The QUBO model lets us study optimization problems with a limited number
of decision variables. We do not measure device noise, the work needed to map the model
onto a device, or the resources needed to run a circuit. Instead, we
compare exact enumeration, which checks every assignment in small
two-route problems, with classical search methods such as simulated
annealing. We also benchmark against PyVRP which is a state-of-the-art vehicle routing solver to serve as a near-optimal reference on full-scale problems.

\subsection{Scientific Contributions}

We make three main scientific contributions:

\begin{enumerate}
    \item \textbf{A diffusion-guided QUBO model for local route optimization.}
    We develop a two-route exchange QUBO that uses learned same-route probabilities to guide customer assignments. These predictions influence both the preference for assigning a customer to a particular route and the preference for keeping pairs of customers together. We derive a bias-dependent capacity penalty from an upper bound on the assignment objective's range and establish that the QUBO ground states preserve the constrained assignment optimum under integral capacity assumptions (Proposition~\ref{prop:capacity-exactness}). We also provide a solver-independent workflow that combines solution sampling, feasibility repair, route reconstruction, and acceptance based on actual travel cost. This connects learned predictions to a complete local optimization process.

    \item \textbf{A detailed evaluation of the QUBO model and its solutions.}
    We develop a testing framework that examines how well the QUBO score reflects actual routing costs. By evaluating every feasible assignment in selected small problems, we measure how well the model ranks possible solutions and whether its best-scoring assignments lead to good routes. We also examine how sampling, repair, and route reconstruction affect the results. On 96 development neighborhoods from 24 graphs, the proposed prediction bias improves graph-weighted Spearman correlation from $0.367$ to $0.410$. The improvement is $0.043$, with a 95\% confidence interval of $[0.022, 0.068]$. These results show that learned predictions improve the agreement between QUBO scores and actual routing costs on the development problems.

    \item \textbf{Comparisons with classical methods and independent testing.}
    We compare the proposed approach with alternative prediction inputs and classical optimization methods to understand the value of learned guidance. We then test its effect on final route costs using 96 new, independent graphs, averaging five simulated-annealing runs per graph. The difference in the primary heuristic-reference gap is $-0.131$ percentage points, with a 95\% confidence interval of $[-0.321, 0.032]$. Although the result favors the proposed approach on average, the interval includes zero, so the improvement in final routing cost is not statistically conclusive.
\end{enumerate}

Together, these contributions provide a clear method for combining diffusion-model predictions with QUBO-based vehicle routing optimization. The work shows how learned information can improve the ranking of possible customer assignments and provides a structured way to test whether these improvements lead to better routes. Our results confirm improved ranking agreement on the development problems, while the independent tests show that a consistent improvement in final routing cost remains to be demonstrated.

%% file: sections/02_related_work.tex
\section{Background and related work}
\label{sec:related}

\paragraph{Classical and exact methods for vehicle routing.}
The vehicle routing problem (VRP) has been studied
using exact algorithms, heuristics, and metaheuristics.
Hybrid genetic search (HGS) combines population-based
search with local improvements, including SWAP*, to
solve the capacitated vehicle routing problem
(CVRP)~\cite{vidal2022hgs}.
PyVRP provides a high-performance implementation
of hybrid genetic search~\cite{wouda2024pyvrp}.
Recent exact methods have also made progress.
RouteOpt uses a modular exact optimization framework
for CVRP and routing problems with time
windows~\cite{you2026routeopt}.
These methods provide strong classical references
for evaluating new routing approaches.
In our experiments, PyVRP serves as a reference
for solution quality and runtime on the full
routing problem, while separate relocate/swap
controls evaluate the extracted assignment problem.

\paragraph{Neural routing and diffusion models.}
Machine learning offers another approach to
solving routing problems.
Attention-based models learn how to construct
routes~\cite{kool2019attention}, while POMO uses
reinforcement learning with multiple starting
points to explore different
solutions~\cite{kwon2020pomo}.
Discrete-state diffusion models learn to reverse
noise added to discrete data~\cite{austin2021discrete}.
DIFUSCO applies graph-based diffusion to
combinatorial problems such as the traveling
salesperson problem and maximum independent
set~\cite{sun2023difusco}.
Constraints Matrix Diffusion (CMD) predicts
which customers should belong to the same route
and uses this information during route
construction~\cite{wang2026cmd}.
Our neural model follows this idea of predicting
customer relationships. We use the resulting
membership probabilities in a different stage:
local optimization of routes that have already
been constructed.

\paragraph{Learning-guided search and improvement.}
Recent research also combines learned information
with classical optimization.
NeuRewriter learns how to modify parts of an
existing solution~\cite{chen2019rewriter}.
Learning to Delegate selects subproblems for
another solver~\cite{li2021delegate}.
NeuroLKH predicts edge scores and node penalties
to guide tour search~\cite{xin2021neurolkh}.
More recently, G{\"u}ckel et
al.~\cite{gueckel2026routing} use learned edge
probabilities to remove unlikely edges and
reduce the search space for classical solvers.
These methods use learned predictions to guide
search decisions or reduce the number of
possibilities considered.
Our approach uses predicted customer
relationships directly in the QUBO objective,
allowing the optimizer to compare alternative
assignments between two existing routes.

\paragraph{Graph reduction and decomposition.}
Reducing problem size is another important
direction in recent VRP research.
Na{\l}{\k e}cz-Charkiewicz et
al.~\cite{nalecz2025coarsening} introduce a graph
coarsening approach that reduces the graph
before optimization and reconstructs solutions
in the original problem.
{\"O}zy{\i}lmaz and Gora~\cite{ozyilmaz2026iccl}
extend graph coarsening to the capacitated
vehicle routing problem with time windows
(CVRPTW), using spatial and temporal information
to group customers.
Pan et al.~\cite{pan2026hlgp} propose a
hierarchical learning approach that divides
large CVRP instances into smaller subproblems.
Rezk and Gora~\cite{rezk2026gnncoarsening}
combine learned graph coarsening with adaptive
QUBO penalties for quantum annealing.
These approaches reduce problem complexity
before optimization.
Our method instead works with a small
neighborhood extracted from an existing solution
and uses learned information to improve its
customer assignments. Graph reduction and
local assignment optimization can therefore
serve as complementary strategies.

\paragraph{Learned formulations and objective models.}
Learning can also help construct the objective
functions used by optimization algorithms.
Xue and Gao~\cite{xue2026formulate} develop
learned reduced-order formulations for generalized
assignment problems with routing constraints.
Okada, Otaki, and
Yoshida~\cite{okada2026charging} use Bayesian
optimization and QUBO solvers for electric
vehicle routing and charging-station decisions,
including a learned quadratic model.
These studies show how learned models can
support optimization beyond direct route
construction.
Our formulation converts fixed same-route
probabilities into unary route-affinity and
pairwise co-assignment coefficients using an
explicit rule. We then evaluate how well the
resulting QUBO scores agree with the actual
costs of reconstructed routes.

\paragraph{QUBO and hybrid quantum optimization.}
QUBO and Ising formulations represent
combinatorial problems using binary variables
and quadratic objective functions.
Binary constraints, slack variables, and
squared penalties are established techniques
for these models~\cite{lucas2014ising,glover2019qubo}.
Exact penalty methods give sufficient penalty weights that preserve
constrained global optima in unconstrained binary formulations~\cite{gusmeroli2022expedis,diezgarcia2022penalty}.
Following this established principle, we derive a neighborhood-dependent
penalty bound that accounts for both the geometric objective and the
learned route-membership bias.

QAOA uses alternating quantum operations
to search for low-cost
solutions~\cite{farhi2014qaoa}.
Warm-started quantum optimization uses
information from a classical relaxation to
initialize the quantum
algorithm~\cite{egger2021warmstart}.
Other methods use operators designed to
preserve feasibility during
optimization~\cite{hadfield2019alternating}.
Holliday, Osaba, and
Luu~\cite{holliday2026hqts} combine route-level
QUBO optimization with tabu search and
evaluate their approach on quantum-annealing
hardware.

Our work focuses on a diffusion-guided
two-route assignment QUBO rather than a
complete route-ordering formulation.
The main experiments use classical simulated
annealing and assess the resulting routes after
reconstruction. This lets us evaluate both how
well the learned assignment scores reflect route
costs and how they affect completed solutions.

\begin{table}[tbp]
\centering
\footnotesize
\setlength{\tabcolsep}{3pt}
\caption{Comparison of representative VRP optimization
approaches. The table summarizes their main
optimization decisions, use of learned information,
and evaluation methods.}
\label{tab:positioning}
\begin{tabularx}{\linewidth}
{@{}p{.19\linewidth}XXX@{}}
\toprule
Method & Main decisions & Role of learning
& Optimization and evaluation\\
\midrule

HGS / PyVRP~\cite{vidal2022hgs,wouda2024pyvrp}
& Complete vehicle routes
& No learned predictions
& Genetic search and local improvement\\

RouteOpt~\cite{you2026routeopt}
& Complete vehicle routes
& No learned predictions
& Exact optimization\\

CMD~\cite{wang2026cmd}
& Route construction
& Predicts customer membership
& Neural construction and decoding\\

NeuRewriter / Delegate~
\cite{chen2019rewriter,li2021delegate}
& Local changes or subproblems
& Guides search decisions
& Classical optimization\\

NeuroLKH~\cite{xin2021neurolkh}
& Tour edges
& Predicts edge and node scores
& Guided tour search\\

Learned edge pruning~\cite{gueckel2026routing}
& Candidate edges
& Predicts promising edges
& Classical solver acceleration\\

Graph coarsening~
\cite{nalecz2025coarsening,ozyilmaz2026iccl}
& Reduced routing graphs
& No learned membership matrix
& Reduction and reconstruction\\

HLGP~\cite{pan2026hlgp}
& Graph partitions
& Learns partition decisions
& Hierarchical decomposition\\

GNN coarsening~\cite{rezk2026gnncoarsening}
& Customer grouping and QUBO
& Learns merge preferences
& Annealing and feasibility tests\\

Learned formulations~
\cite{xue2026formulate,okada2026charging}
& Assignment or charging decisions
& Learns model information
& Surrogate-based optimization\\

HQTS~\cite{holliday2026hqts}
& Route-level TSP decisions
& No learned predictions
& Hybrid quantum-classical search\\

Present method
& Two-route customer assignments
& Predicts same-route preferences
& QUBO, repair, and true-cost acceptance\\

\bottomrule
\end{tabularx}
\end{table}

%% file: sections/03_problem_and_baseline.tex
% Section 3: problem setting and frozen neural model.
% Model and inference details are retained once in Appendix A.1--A.2.

\section{Problem Setting and Frozen Neural Model}
\label{sec:problem-model}

\subsection{CVRP and Route-Membership Predictions}
\label{sec:cvrp-membership}

We consider the capacitated vehicle routing problem (CVRP) on a complete
Euclidean graph $G=(V,E)$. The node set consists of a depot $0$ and
customers $V_c=\{1,\ldots,n\}$. Each node has coordinates $v_i$, each
customer $i$ has demand $q_i\geq 0$, and all vehicles have capacity
$Q>0$. Travel distances are $d_{ij}=\lVert v_i-v_j\rVert_2$.
A feasible solution $R$ is a set of ordered depot-to-depot routes in
which every customer is visited exactly once and the total demand on
each route is at most $Q$. Its travel cost is
\begin{equation}
  C(R)=\sum_{r\in R}\;\sum_{\substack{(i,j)\text{ consecutive}\\
                                  \text{in }(0,r,0)}}d_{ij}.
  \label{eq:cvrp-cost}
\end{equation}
We do not allow split deliveries or include fixed vehicle charges or a
limit on the number of vehicles. An exchange may empty a route, in
which case the empty route is removed.

For a reference route solution, define a binary membership matrix
$M\in\{0,1\}^{n\times n}$ by
\[
 M_{ij}=\mathbb{1}\{\text{customers }i\text{ and }j\text{ belong to the same route}\},
 \qquad i\neq j,\qquad M_{ii}=0.
\]
The learned symmetric matrix $P=(p_{ij})\in[0,1]^{n\times n}$, with
$p_{ii}=0$, estimates these customer relationships. Its entries refer
to shared route membership, not to consecutive visits or route order.
Because pairwise scores do not enforce transitivity, thresholding
$P$ need not produce a valid route partition. Moreover, the
scores are not assumed to be calibrated probabilities, and different
high-quality reference solutions may produce different membership
labels.

We treat $P$ as a fixed input to local refinement. The optimization
variables introduced in Section~\ref{sec:diffusion-qubo}
represent customer reassignment and capacity slack; the prediction
matrix itself is not optimized.

\subsection{Frozen Neural Model and Initial Solution}
\label{sec:frozen-model}

A pretrained graph encoder and discrete graph denoiser produce the
membership matrix $P$ through 50 denoising steps. The implemented
inference procedure uses a reverse posterior-mixture sampler.

A separate neural construction policy uses global customer information
and local membership information to build an initial feasible route
solution $R_0$. Its capacity-aware decoder generates routes from 16
initial-customer starts, and we retain the least-cost feasible
solution. The membership matrix $P$ and initial routes $R_0$ are
computed once per graph and shared by all refinement methods.

The denoiser and construction policy are pretrained and kept frozen
throughout all experiments. Their architectures, training
configurations, and checkpoint details are provided in
Appendix~\ref{app:frozen-neural}, while the 50-step inference procedure
is detailed in Appendix~\ref{app:membership-score-inference}.

Figure~\ref{fig:refinement-workflow} shows how the fixed predictions
guide local exchanges and how actual travel cost determines which
changes we keep.

\begin{figure}[H]
\centering
\input{\paperroot figures/refinement_workflow.tex}
\caption{Route refinement with simulated annealing. We compute $P$ and
$R_0$ once per graph, then consider up to two exchanges per round.
We stop after a round without improvement or after three rounds.}
\label{fig:refinement-workflow}
\end{figure}
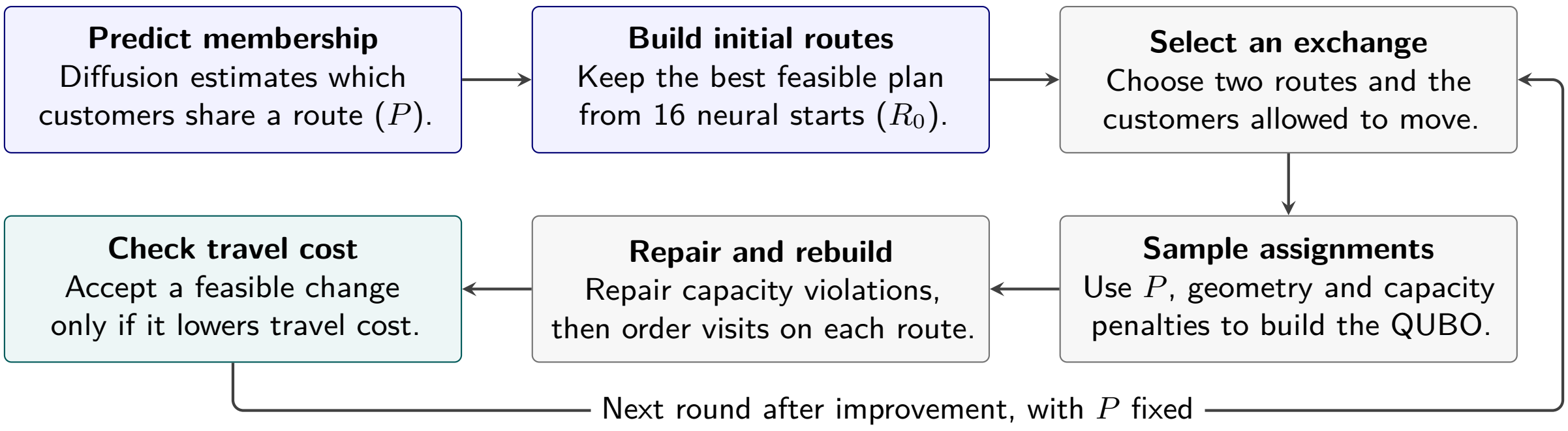

%% file: figures/refinement_workflow.tex
\begin{tikzpicture}[
  workflow stage/.style={draw=black!55, fill=black!3, rounded corners=2pt,
    text width=4.35cm, minimum height=1.48cm, inner sep=4pt,
    align=center, font=\sffamily\footnotesize},
  workflow input/.style={workflow stage, draw=blue!45!black, fill=blue!5},
  decision/.style={workflow stage, draw=teal!70!black, fill=teal!7},
  flow/.style={->, >=stealth, thick, draw=black!75}
]
  \node[workflow input] (predict) at (0,0)
    {\textbf{Predict membership}\\Diffusion estimates which\\customers share a route ($P$).};
  \node[workflow input] (start) at (5.35,0)
    {\textbf{Build initial routes}\\Keep the best feasible plan\\from 16 neural starts ($R_0$).};
  \node[workflow stage] (select) at (10.7,0)
    {\textbf{Select an exchange}\\Choose two routes and the\\customers allowed to move.};
  \node[workflow stage] (sample) at (10.7,-2.12)
    {\textbf{Sample assignments}\\Use $P$, geometry and capacity\\penalties to build the QUBO.};
  \node[workflow stage] (repair) at (5.35,-2.12)
    {\textbf{Repair and rebuild}\\Repair capacity violations,\\then order visits on each route.};
  \node[decision] (accept) at (0,-2.12)
    {\textbf{Check travel cost}\\Accept a feasible change\\only if it lowers travel cost.};

  \draw[flow] (predict) -- (start);
  \draw[flow] (start) -- (select);
  \draw[flow] (select) -- (sample);
  \draw[flow] (sample) -- (repair);
  \draw[flow] (repair) -- (accept);
  \draw[flow, rounded corners=3pt] (accept.south) -- (0,-3.35)
    -- node[fill=white, font=\sffamily\footnotesize, inner sep=3pt]
      {Next round after improvement, with $P$ fixed}
    (13.48,-3.35) |- (select.east);
\end{tikzpicture}

%% file: sections/04_qubo_method.tex
% Section 4: diffusion-guided exchange QUBO and capacity guarantee.
% Supporting algebra and reorder operator are in Appendix A.

\section{Diffusion-Guided QUBO Formulation}
\label{sec:diffusion-qubo}

\subsection{Two-Route Exchange and Reconstruction}
\label{sec:two-route-exchange}

We improve an existing CVRP solution by reassigning customers between
one pair of routes at a time. Let $a$ and $b$ be the selected routes,
and let $U=\{u_1,\ldots,u_m\}$ be the movable customers. The remaining
customers $F_a$ and $F_b$ keep their route membership. Their fixed
loads are $f_r=\sum_{j\in F_r}q_j$ for $r\in\{a,b\}$.

For each movable customer, a binary variable $y_i=1$ assigns $u_i$
to route $a$, while $y_i=0$ assigns it to route $b$. The resulting
route loads are
\begin{equation}
\begin{aligned}
 L_a(y) &= f_a+\sum_{i=1}^{m}q_{u_i}y_i,\\
 L_b(y) &= f_b+\sum_{i=1}^{m}q_{u_i}(1-y_i).
\end{aligned}
\label{eq:exchange-loads}
\end{equation}
The set of capacity-feasible assignments is
\begin{equation}
 \mathcal{F}=\bigl\{y\in\{0,1\}^m:
 L_a(y)\leq Q,\;L_b(y)\leq Q\bigr\}.
 \label{eq:exchange-feasible-set}
\end{equation}
Each extracted neighborhood contains the current solution's assignment, so
$\mathcal{F}$ is nonempty.

The QUBO determines route membership, not customer visiting order.
For a proposed assignment, we therefore rebuild both affected routes:
we sort customer IDs, apply deterministic nearest-neighbor ordering,
and improve each route with 2-opt. This ordering step can move
customers within their assigned routes, including customers in
$F_a$ and $F_b$. Let $\rho(y)$ be the reconstructed full CVRP
solution, with all other routes unchanged, and let $C(\rho(y))$ be
its actual travel cost. A separate ordering QUBO and its checks are
documented in Appendix~\ref{app:reorder}; the main experiments study
customer reassignment.

\subsection{Geometry-Based Assignment Cost}
\label{sec:geometry-cost}

We first construct a geometric estimate of assignment quality. For
movable customer $u_i$ and route $r\in\{a,b\}$, let $I_{ir}$ be the
cheapest single-customer insertion cost into the current order of
the fixed customers $F_r$:
\begin{equation}
 I_{ir}=\min_{(j,k)\text{ consecutive in }(0,F_r,0)}
       \bigl(d_{j,u_i}+d_{u_i,k}-d_{jk}\bigr).
 \label{eq:geometric-insertion}
\end{equation}
The depot is included as both route boundaries; an empty fixed route
therefore uses the depot-to-depot edge.

Define the same-route indicator and the distance-based pair weight as
\begin{equation}
\begin{aligned}
 t_{ij}(y)&=1-y_i-y_j+2y_i y_j
              =\mathbb{1}\{y_i=y_j\},\\
 g_{ij}&=\frac{\gamma\,d_{u_i,u_j}}{\max(m-1,1)},
             \qquad i<j,\quad \gamma=1.
\end{aligned}
\label{eq:assignment-pair-terms}
\end{equation}
The geometric assignment objective is
\begin{equation}
 S(y)=\sum_{i=1}^{m}
 \bigl[y_i I_{ia}+(1-y_i)I_{ib}\bigr]
 +\sum_{i<j}g_{ij}t_{ij}(y).
 \label{eq:geometric-surrogate}
\end{equation}
The first term estimates the cost of placing each customer in a route.
The second discourages placing distant movable customers together.
Since insertion costs are computed separately, $S(y)$ does not
capture the full effect of moving several customers or rebuilding
their visiting order. We therefore evaluate it against the actual
reconstructed cost $C(\rho(y))$.

\subsection{Learned Route-Membership Guidance}
\label{sec:learned-bias}

We use the fixed prediction matrix $P$ from Section~\ref{sec:cvrp-membership}
to adjust the geometric score. For customer $u_i$ and route $r$,
define its average affinity to the fixed route customers as
\begin{equation}
 a_{ir}=\begin{cases}
 \displaystyle \frac{1}{|F_r|}\sum_{j\in F_r}p_{u_i,j},
   &F_r\neq\varnothing,\\[4pt]
 \frac12, &F_r=\varnothing.
 \end{cases}
 \label{eq:route-affinity}
\end{equation}
To put the learned preferences on a geometric cost scale, let
\begin{equation}
 s=\operatorname{mean}\{I_{ir}:I_{ir}>0\},
 \label{eq:learned-scale}
\end{equation}
with $s=1$ if no positive insertion cost exists.

The learned bias combines individual route preferences with
pairwise same-route preferences:
\begin{equation}
\begin{aligned}
 B(y;P)={}&s\sum_{i=1}^{m}
 \bigl[y_i(1-a_{ia})+(1-y_i)(1-a_{ib})\bigr]\\
 &+\sum_{i<j}w_{ij}t_{ij}(y),
 \qquad w_{ij}=s\bigl(1-2p_{u_i,u_j}\bigr).
\end{aligned}
\label{eq:learned-membership-bias}
\end{equation}
A customer with higher affinity to a route receives a lower
assignment cost for that route. When $p_{u_i,u_j}>1/2$, the pair
weight $w_{ij}$ is negative and rewards assigning both customers to
the same route. These are preferences, not hard constraints.
The matrix $P$ is held fixed while the binary assignments are optimized.

The pairwise term has the form of Binder's loss with equal costs for
incorrectly grouping and incorrectly separating a pair~\cite{binder1978bayesian}.
For a predicted same-route probability $p=p_{u_i,u_j}$ and a decision
$t=t_{ij}(y)$, the expected disagreement is
$p(1-t)+(1-p)t=p+(1-2p)t$.
Since $p$ is fixed, dropping the constant and scaling by $s$ gives
the coefficient $w_{ij}=s(1-2p)$ in Eq.~\eqref{eq:learned-membership-bias}.

For implementation, we use the upper-triangle QUBO convention
\begin{equation}
 E(z)=\kappa+\sum_k h_k z_k+\sum_{k<\ell}J_{k\ell}z_k z_\ell.
 \label{eq:upper-triangle-qubo}
\end{equation}
With learned-bias strength $\alpha\geq0$, the additional constant,
linear, and pairwise coefficients contributed by $\alpha B(y;P)$ are
\begin{equation}
\begin{aligned}
 \Delta\kappa
   &=\alpha s\sum_i(1-a_{ib})+\alpha\sum_{i<j}w_{ij},\\
 \Delta h_i
   &=\alpha\!\left[s(a_{ib}-a_{ia})
      -\sum_{j\ne i}w_{\min(i,j),\max(i,j)}\right],\\
 \Delta J_{ij}&=2\alpha w_{ij},\qquad i<j.
\end{aligned}
\label{eq:learned-qubo-coefficients}
\end{equation}
These increments describe the learned terms only; the geometric
objective and capacity penalties contribute their own coefficients.
The constant does not change the minimizing assignment, but is
included when checking energies. The primary experiments use the
probability-mode bias in Eq.~\eqref{eq:learned-membership-bias}.
The confidence-weighted alternative and general coefficient algebra
are given in Appendix~\ref{app:algebra}.

\begin{figure}[tbp]
\centering
\includegraphics[width=.98\linewidth]{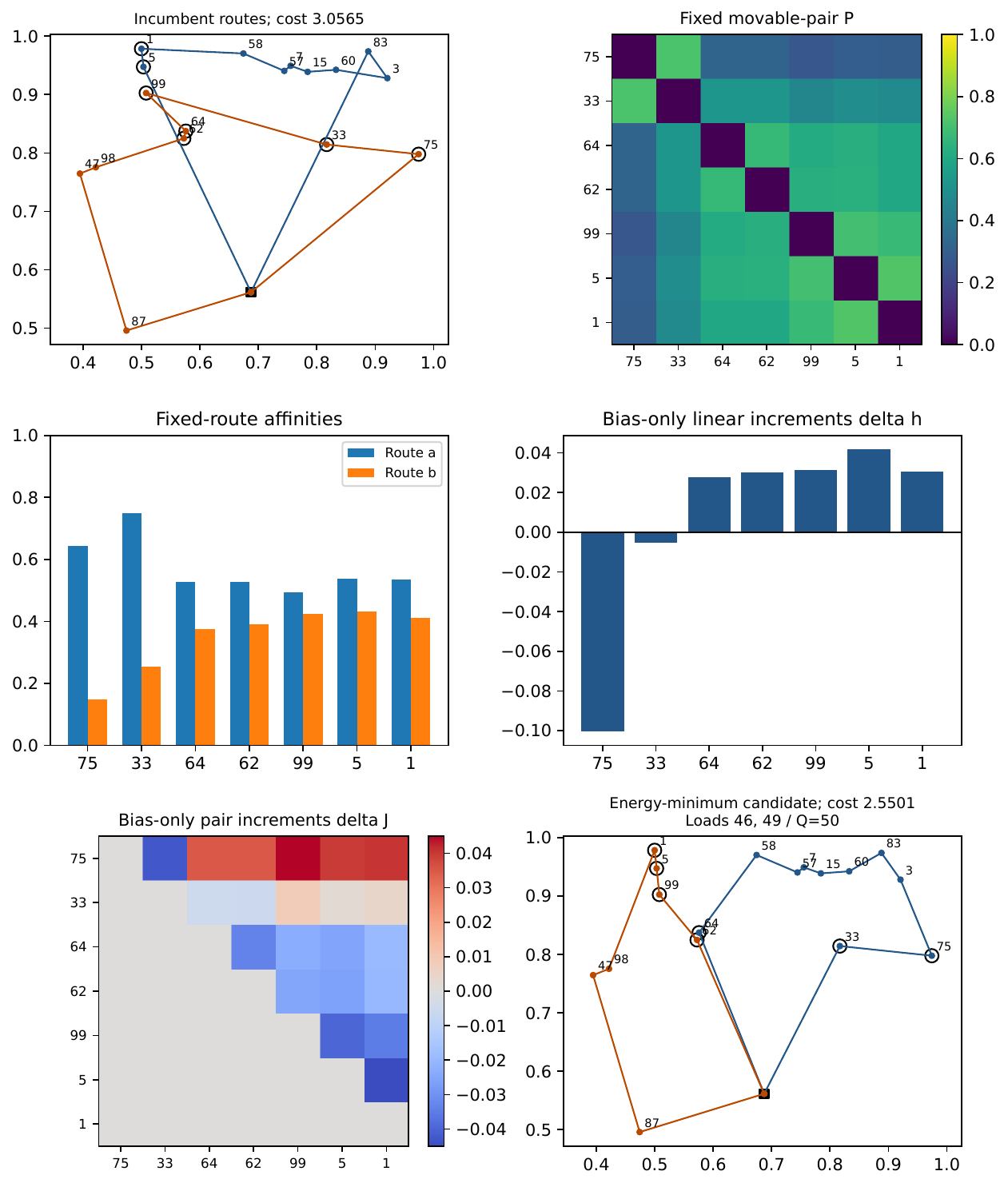}
\caption{Formation of learned QUBO coefficients in a fixed development
exchange selected by graph identity and structural criteria, without
filtering by outcome. The six panels show the current routes, fixed
same-route matrix $P$, route affinities, bias-only linear and pairwise
increments at $\alpha=0.25$, and the exactly enumerated minimum-energy
feasible assignment after deterministic reconstruction. Coefficient
panels exclude capacity-penalty widening; the candidate is shown before
applying the strict-improvement acceptance rule.}
\label{fig:coefficient-formation}
\end{figure}

\subsection{Capacity Constraints and Penalty Guarantee}
\label{sec:qubo-capacity}

We encode the capacity inequalities that can be violated by adding
nonnegative slack variables. For a route whose capacity constraint is
retained, its maximum possible slack is $H_r=Q-f_r$. With integer $H_r>0$, let
$b_r=\lfloor\log_2 H_r\rfloor+1$ and use binary weights
\begin{equation}
 1,\;2,\;\ldots,\;2^{b_r-2},\;
 H_r-\bigl(2^{b_r-1}-1\bigr).
 \label{eq:capped-slack-weights}
\end{equation}
For $b_r=1$ the list consists only of $H_r=1$; for $H_r=0$
there are no slack bits. These weights can represent every integer
from $0$ to $H_r$. A capacity constraint is omitted whenever the maximum
attainable route load does not exceed $Q$. Let $\mathcal{R}_{\mathrm{pen}}$
be the set of routes whose capacity constraints are retained. The exact
representation assumes integer demands, fixed loads, and capacity.

The complete QUBO energy is
\begin{equation}
 E_\alpha(y,u;P)=S(y)+\alpha B(y;P)
       +A_\alpha\sum_{r\in\mathcal{R}_{\mathrm{pen}}}
         \bigl(L_r(y)+u_r-Q\bigr)^2,
 \label{eq:full-diffusion-qubo}
\end{equation}
where $u_r$ is the binary-encoded slack of route $r$.
Since the learned bias changes the range of the assignment objective,
a penalty calibrated solely to the geometric objective may no longer
guarantee capacity feasibility when $\alpha>0$. Following the exact
penalty principle, we bound the range of the unpenalized assignment
objective $F_\alpha(y)=S(y)+\alpha B(y;P)$ by $D_\alpha$ and choose a
penalty weight that strictly exceeds this bound:
\begin{equation}
\begin{aligned}
 D_\alpha={}&\sum_i|I_{ia}-I_{ib}|+\sum_{i<j}g_{ij}\\
 &+\alpha\!\left[
    s\sum_i|a_{ib}-a_{ia}|+\sum_{i<j}|w_{ij}|\right],\\
 A_\alpha={}&1.5\max(D_\alpha,10^{-9}).
\end{aligned}
\label{eq:penalty-bound}
\end{equation}

\begin{proposition}[Exactness of the capacity-penalty formulation]
\label{prop:capacity-exactness}
Suppose that $\mathcal{F}$ is nonempty and that customer demands, fixed
route loads, and vehicle capacity are integers. Under the slack
encoding in Eq.~\eqref{eq:capped-slack-weights} and the penalty selection
in Eq.~\eqref{eq:penalty-bound}, every capacity-violating QUBO state has
strictly higher energy than every zero-penalty feasible state.
Consequently, the assignment components of the global QUBO minimizers
coincide with the minimizers of the constrained assignment objective:
\[
 \min_{y,u}E_\alpha(y,u;P)=\min_{y\in\mathcal{F}}F_\alpha(y).
\]
\end{proposition}

\begin{proof}
Each feasible assignment admits representable slack $u_r=Q-L_r(y)$
for every retained constraint, making the penalty zero. Conversely,
any capacity-violating assignment violates at least one retained
constraint and produces a nonzero integer residual for every possible
slack encoding. Its total penalty is therefore at least $A_\alpha$.

The binary variables $y_i$ and same-route indicators $t_{ij}(y)$ take
values in $\{0,1\}$. Bounding the change of each term in
Eqs.~\eqref{eq:geometric-surrogate} and~\eqref{eq:learned-membership-bias} by the
absolute value of its coefficient (and using $g_{ij}\geq0$) gives
$|F_\alpha(y)-F_\alpha(y')|\leq D_\alpha$ for all assignments $y,y'$.
Since $A_\alpha>D_\alpha$, every capacity-violating state has energy
at least $A_\alpha-D_\alpha>0$ above that of any zero-penalty feasible
state. A feasible assignment with a nonzero slack penalty also
cannot be globally optimal: replacing its slack values with correct
ones strictly decreases its energy without changing $F_\alpha(y)$.
Thus every global QUBO minimizer has zero penalty, and every constrained
minimizer extends to a QUBO ground state with the same objective value.
\end{proof}

Proposition~\ref{prop:capacity-exactness} establishes exactness for the
assignment surrogate, not for the reconstructed travel cost
$C(\rho(y))$. The guarantee applies to global minima rather than
arbitrary samples returned by approximate solvers. The choice of
$A_\alpha$ also changes the QUBO coefficient scales, motivating the
penalty-only control in Section~\ref{sec:baselines}.
Additional encoding details are in Appendix~\ref{app:qubo-support}.

\subsection{QUBO Size and Complexity}
\label{sec:qubo-size}

For $m$ movable customers and $b_a,b_b$ capacity-slack bits,
the exchange QUBO uses $m+b_a+b_b$ binary variables; an omitted
constraint contributes no bits. Learned guidance introduces up to
$m(m-1)/2$ customer-pair terms, while capacity penalties add
interactions involving assignment and slack variables.

A dense QUBO representation requires quadratic storage in its total
bit count. Exhaustively evaluating customer assignments requires up
to $2^m$ route reconstructions, in addition to feasibility checks.
The pairwise learned contribution can grow more rapidly with $m$
than the unary insertion contribution. These costs motivate the use
of small neighborhoods for local refinement and for the exhaustive
evaluations in this study.

%% file: sections/05_refinement_framework.tex
\section{How the route-refinement process works}
\label{sec:framework}
The process uses fixed predictions of which customers are likely to share
a route. It follows five steps: choose customers to reconsider, build a
QUBO (a quadratic objective over binary decisions), generate possible
assignments, rebuild routes that meet the capacity limits, and keep only
changes that reduce actual travel cost. Different solvers can use this
process, but they may search different sets of possible solutions, have
different time limits, and stop under different rules.

\subsection{Choosing candidate changes and accepting improvements}
The experiments find possible exchanges between two routes in two
ways: they focus either on customers whose route membership is uncertain
or on customer locations. The methods combine the candidates and remove
duplicates. They then match the number of proposals and proposal size,
measured by the number of movable customers. The guided method ranks
proposals from smallest to largest average difference between a movable
customer's predicted fit to the two routes, $|a_{ia}-a_{ib}|$. Smaller
differences mean the prediction is less clear about which route fits
better. The matched-random method orders the same proposals using a fixed
hash rule, a repeatable way to set their order. Since $P$
also helps form the candidate pool, the comparison tests different
rankings within a pool partly shaped by $P$.

\begin{enumerate}
\item Compute and save the prediction matrix $P$ and a feasible starting
route plan $\R_0$.
\item In each round, rank the eligible proposals and select at most two,
using the fixed rule for matching neighborhood sizes.
\item For each selected proposal that still applies, build its QUBO for
the sampling method. Classical search instead receives the same customer-
assignment problem and route-rebuilding task.
\item For simulated annealing (SA), collect the required samples and
decode assignments from the decision bits, ignoring the slack bits (extra
bits used to represent unused capacity). Greedily repair capacity
violations using the geometric estimate, an approximate score used to
guide repair. Discard assignments that cannot be repaired.
\item Remove duplicate assignments, rebuild their routes, and select the
feasible candidate with the lowest actual travel cost. Check that the
complete route plan still meets all constraints.
\item Accept a change only if $C(\R')<C(\R)-10^{-9}$. Remove empty
routes, and stop after a round without improvement or after three rounds.
\end{enumerate}
Although Proposition~\ref{prop:capacity-exactness} guarantees capacity
feasibility at the global QUBO minimum, approximate solvers need not
reach such a minimum. Feasibility repair is therefore retained as an
explicit part of the refinement procedure.

The control methods use the same extracted candidates in the first round.
After an accepted change, later routes and candidates may differ. The
methods can therefore follow different paths even from the same starting
plan.

\subsection{What each comparison tells us}
Checking every feasible assignment identifies the lowest reconstructed
route cost within a fixed exchange neighborhood. This allows us to
evaluate the QUBO formulation separately from the sampling algorithm;
these local checks do not establish global CVRP optimality. Repeated relocate/swap
search tests classical methods on the same local assignment task by
repeatedly moving or swapping customers. Comparing SA with uniformly random
binary assignments shows whether sampling guided by the QUBO score helps
beyond unbiased sampling; both use the same repair and route-rebuilding
steps. PyVRP solves
the full routing problem and provides a separate benchmark for route
quality and runtime. These comparisons serve different purposes and do
not use the same search spaces or total computing budgets.

%% file: sections/05_experimental_design.tex
\newpage
\section{Experimental Setup}
\label{sec:experiments}

Table~\ref{tab:experiment-overview} distinguishes tests of individual
exchanges from comparisons of complete route plans.

\begin{table}[H]
\centering\small
\caption{Experimental design. The first three tests share 96 neighborhoods
from 24 development graphs. The last two use 96 independent graphs.}
\label{tab:experiment-overview}
\input{\paperroot tables/experiment_overview.tex}
\end{table}

\subsection{Datasets and Evaluation Protocol}
\label{sec:datasets}

We evaluate the formulation on two separate sets of synthetic CVRP instances. The development set contains 24 graphs and four fixed two-route neighborhoods per graph (96 neighborhoods in total), each with at most eight movable customers. We enumerate these neighborhoods to evaluate how well QUBO scores agree with reconstructed route costs. In probability mode, we test $\alpha\in\{0,0.25,0.5,1,2,4\}$ and select $\alpha=0.25$ as the positive value that minimizes the graph-weighted mean regret, defined as the difference between the reconstructed cost of the minimum-energy feasible assignment and the lowest achievable reconstructed cost within the same neighborhood. Ties favor smaller values.

The independent test set consists of 96 newly generated graphs: 32 each with $n=20$, $50$, and $100$ customers and respective vehicle capacities $Q=30$, $40$, and $50$. Depot and customer coordinates are sampled uniformly from the unit square, and customer demands are uniform integers from 1 to 9. 

For each independent graph $g$, we use a fixed heuristic reference cost $C_g^{\mathrm{ref}}$: the lower feasible continuous-Euclidean cost from two direct PyVRP runs, requesting 1~s  and 3~s. PyVRP internally uses scaled, rounded distances, but all reported routes are rescored using continuous Euclidean distances. We use this common near-optimal baseline across all methods on a given graph, noting that it serves as a strong heuristic reference rather than a certified global optimum.

\subsection{Baselines and Experimental Settings}
\label{sec:baselines}

\paragraph{Exact local evaluation.}
For each development neighborhood with $m$ movable customers, we enumerate all $2^m$ assignment choices, check capacities directly, and minimize the slack penalty consistently. By Proposition~\ref{prop:capacity-exactness}, the minimum over these feasible assignments also gives the global QUBO minimum when the default penalty is used. Only capacity-feasible assignments enter the ranking comparisons. The best reconstructed cost in the neighborhood is
\[
    C^*=\min_{y\in\mathcal{F}} C\bigl(\rho(y)\bigr),
\]
where $\mathcal{F}$ is the set of capacity-feasible assignments and $\rho$ is the deterministic reconstruction procedure described in Section~4.1. This reference measures the quality of a local assignment and its reconstruction.

We compare the actual diffusion scores with a flat-score baseline ($p_{ij}=0.5$), shuffled pair scores, geometry-ranked scores with the same marginal distribution, and an oracle membership matrix computed from a heuristic reference solution. The oracle membership matrix is constructed from a heuristic reference solution and is used solely to assess the potential value of reference-informed membership guidance, rather than as an input to the proposed refinement method in practical use. We also include a zero-bias objective. Since the sufficient penalty in Eq.~\eqref{eq:penalty-bound} accounts for $\alpha$ to ensure the exactness established in Proposition~\ref{prop:capacity-exactness}, positive bias can change the scale of the capacity penalties. To distinguish learned assignment preferences from penalty scaling, a penalty-only control uses the unbiased objective with the penalty weight of the positive-bias formulation. All fixed-neighborhood comparisons retain the same extracted problem, reconstruction procedure, and simulated-annealing (SA) seeds. Fixed-read experiments use five seeds and eight SA reads of 32 sweeps per seed.

\paragraph{Independent refinement comparison.}
The primary test compares guided SA with $\alpha=0.25$ against guided SA with $\alpha=0$. Both start from the same cached neural routes and membership matrix, use seeds $0,\ldots,4$, eight reads of 32 sweeps, at most six movable customers, up to two neighborhood proposals per round, and a limit of three refinement rounds. Unlike the fixed-neighborhood penalty-only control, this comparison does not isolate the two effects.

Four further refinement arms are exploratory: matched-random neighborhood ranking with $\alpha=0$ and $\alpha=0.25$, guided classical relocate/swap search with five starts, and guided biased SA followed by a separate five-start classical polishing stage. Guided ranking favors small average route-affinity margins; matched-random ranking orders the same eligible candidate pool using a deterministic hash. The pool itself partly depends on the membership-score matrix. These six refinement arms, five seeds, and 96 graphs produce 2,880 final graph--seed--arm outcomes. Direct PyVRP solves the complete CVRP independently and is reported as a full-instance reference.

\subsection{Evaluation Metrics}
\label{sec:metrics}

\paragraph{QUBO ranking and local solution quality.}
We measure agreement between assignment energies and reconstructed route costs using Spearman correlation and Kendall's $\tau_b$. Twelve neighborhoods with constant score vectors have undefined correlations and are excluded from correlation averages; the remaining 84 contribute after averaging within graph. We also report the regret of the feasible minimum-energy assignment relative to $C^*$, the percentage of neighborhoods where that assignment reaches $C^*$, and the percentage where one of the four lowest-energy assignments reaches $C^*$.

\paragraph{Final routing cost.}
For a completed route solution $R$ on graph $g$, the heuristic-reference gap is
\begin{equation}
    g_g(R)=100\,\frac{C(R)-C_g^{\mathrm{ref}}}{C_g^{\mathrm{ref}}}.
    \label{eq:heuristic-gap}
\end{equation}
The primary effect is the graph-paired difference in this gap, $\alpha=0.25$ minus $\alpha=0$, measured in percentage points; a negative value favors positive bias. We also report paired absolute-cost differences. Five solver seeds are first averaged within each graph, so the independent test contains 96 statistical units. We compute 95\% percentile confidence intervals using 10,000 graph-level bootstrap resamples, preserving the three size groups for the pooled independent comparison. The three per-size intervals each use 32 graphs. Secondary comparisons are exploratory, and their intervals are not corrected for multiple comparisons.

\paragraph{Time and feasibility.}
We report final-solution feasibility, observed travel cost, and execution time.  neural-method timings include synchronized GPU membership-score inference, initial route construction, and complete CPU refinement, with cached inference charged to each arm. Loading, warm-up, training, and I/O are excluded. Some development comparisons use sampling-only time limits, whereas classical-search limits include reconstruction; they should not be treated as equal end-to-end computational budgets. Additional model configurations, QUBO correctness checks, membership-score calibration results, and fixed-subproblem solver diagnostics are reported in Appendices~\ref{app:algebra} and~\ref{app:diagnostics}.

%% file: tables/experiment_overview.tex
\renewcommand{\arraystretch}{1.12}
\begin{tabularx}{\linewidth}{@{}>{\raggedright\arraybackslash}p{.25\linewidth}
  >{\raggedright\arraybackslash}p{.28\linewidth}
  >{\raggedright\arraybackslash}X@{}}
\toprule
Experiment & Evaluation sample & Research question\\
\midrule
Exact enumeration & All assignments in 96 fixed neighborhoods &
How closely do the rankings by energy and reconstructed cost agree?\\
\addlinespace
Alternative scores & 96 neighborhoods, five seeds per graph &
Do diffusion scores lower local cost compared with simpler inputs?\\
\addlinespace
Repair diagnostics & 3,840 samples per bias setting &
How often do samples satisfy capacity limits before and after repair?\\
\midrule
Independent routing test & 96 new graphs, five seeds per graph for each method &
Does adding the bias to guided simulated annealing lower final route cost?\\
\addlinespace
Classical benchmarks & 96 new graphs, PyVRP budgets of 1~s and 3~s &
How do route costs and runtimes compare with classical search and direct PyVRP?\\
\bottomrule
\end{tabularx}

%% file: sections/06_results.tex
\section{Results}
\label{sec:results}

On the development graphs, the QUBO ranked local assignments more
accurately when it used diffusion predictions. Its four lowest-energy
choices included a solution with the best local travel cost in
$79.17\%$ of neighborhoods, up from $75.00\%$.
On 96 new graphs, guided simulated annealing (SA) with this bias
improved the starting routes on 89 graphs. Compared with the same search without bias, the
estimated gain was small and the confidence interval included zero.

\subsection{How well does QUBO energy rank assignments?}
\label{sec:results-fidelity}

For each of 96 fixed two-route neighborhoods on 24 development graphs,
we enumerated all assignments and kept those that met the capacity
limits. We ranked them twice, first by QUBO energy and then by travel
cost after rebuilding the routes. The closer the rankings, the more
reliably low energy points to short routes.

\paragraph{Agreement across the ranking.}
Spearman's $\rho$ measures how closely the ranks agree. Kendall's
$\tau_b$ measures how consistently the two rankings order pairs of
assignments, accounting for ties. Higher values indicate closer
agreement on both measures. We could compute the correlations in 84
neighborhoods. In the other 12, constant scores gave no ordering to
compare. We averaged within each graph first so that all 24 graphs
carried equal weight.

\begin{table}[htbp]
\centering\footnotesize\setlength{\tabcolsep}{3pt}
\caption{Agreement between QUBO energy and reconstructed costs on the
development graphs. Differences are $\alpha=0.25$ minus $\alpha=0$.
Lower regret and higher values of all other measures indicate better
performance. Differences in the last two rows are in percentage points.}
\label{tab:dev-fidelity}
\begin{tabularx}{\linewidth}{@{}Xrrrr@{}}
\toprule
Metric & $\alpha=0$ & $\alpha=0.25$ & Difference & 95\% CI\\
\midrule
Spearman $\rho$ & 0.367 & 0.410 & 0.043 & $[0.022,0.068]$\\
Kendall $\tau_b$ & 0.290 & 0.317 & 0.027 & $[0.010,0.046]$\\
Regret at minimum energy & 0.0671 & 0.0534 & $-0.0137$ & $[-0.0322,0.0021]$\\
Best local cost reached at rank 1 (\%) & 46.88 & 53.12 & 6.25 & $[0.00,13.54]$\\
Top-four recall (\%) & 75.00 & 79.17 & 4.17 & $[1.04,8.33]$\\
\bottomrule
\end{tabularx}
\end{table}

With the learned bias, Spearman's $\rho$ rose from $0.367$ to $0.410$
and Kendall's $\tau_b$ rose from $0.290$ to $0.317$
(Table~\ref{tab:dev-fidelity}). The gain in \emph{top-four recall} was
$4.17$ percentage points. This measures how much more often a shortlist
of four contained an assignment with the best reconstructed cost.

\paragraph{How to read the intervals.}
We paired the two settings on each graph and averaged the within-graph
differences. To estimate how much that average might vary with the
sample of graphs, we drew 10,000 bootstrap samples of whole
graphs with replacement, keeping each pair together. We took the 2.5th and 97.5th percentiles
of these averages as the limits of the 95\% confidence interval (CI).

For Spearman's $\rho$, the estimated increase was $0.043$ and the
interval $[0.022,0.068]$ lay entirely above zero. The intervals for
Kendall's $\tau_b$ and top-four recall also favored the bias. We
selected $\alpha=0.25$ on these same graphs, so these results describe
performance on the development set.

\paragraph{Quality of the first choice.}
A ranking can improve even when the first choice stays the same.
We measured \emph{regret}, the extra travel cost of the lowest-energy
feasible assignment relative to the best reconstructed cost in its
neighborhood. With bias, the first choice reached that best cost in
51 of 96 neighborhoods, up from 45. Regret fell in nine neighborhoods,
rose in five and stayed the same in 82. Mean regret fell from $0.0671$
to $0.0534$ cost units. The estimated difference of $-0.0137$ had a
95\% CI of $[-0.0322,0.0021]$, leaving the average benefit of taking
the first choice uncertain.

In a separate check, QUBO energies matched independently expanded
formulas in all 36 exhaustive test configurations covering capacity,
slack and route reordering (Appendix~\ref{app:algebra}).
Appendix~\ref{app:diagnostics} gives further solver checks and a worked
example in which the lowest-energy assignment leads to a longer route.

\subsection{Do diffusion scores improve on simpler inputs?}
\label{sec:results-guidance}

On the same 96 development neighborhoods, we held the SA seeds and
route reconstruction procedure fixed and varied the information
supplied to the QUBO. For each run, we kept the cheaper of the starting
solution and the reconstructed candidate. We compared these retained costs across methods.

\begin{table}[htbp]
\centering\footnotesize\setlength{\tabcolsep}{4pt}
\caption{Reconstructed local cost with diffusion scores minus cost
with each control, using five SA seeds per graph. Negative differences
favor diffusion. The oracle serves only as a diagnostic.}
\label{tab:score-controls}
\begin{tabularx}{\linewidth}{@{}Xrr@{}}
\toprule
Control & Cost difference & 95\% CI\\
\midrule
No bias & $-0.00158$ & $[-0.00704,0.00392]$\\
Flat scores & $-0.00158$ & $[-0.00704,0.00392]$\\
Shuffled scores & $-0.00248$ & $[-0.01032,0.00561]$\\
Geometry-ranked & $-0.00002$ & $[-0.00418,0.00450]$\\
Penalty only & $-0.00065$ & $[-0.00496,0.00431]$\\
Oracle (diagnostic) & $-0.00159$ & $[-0.00976,0.00640]$\\
\bottomrule
\end{tabularx}
\end{table}

The geometry control helps isolate the value of the learned predictions.
It preserves the distribution of scores but assigns them according to
customer distances. The mean cost difference between diffusion and
geometry was only $-0.00002$ units (95\% CI $[-0.00418,0.00450]$).
All six point estimates favored diffusion, but every interval included
zero (Table~\ref{tab:score-controls}). The results leave open how much
routing value the learned scores add beyond geometry or the change in
penalty scale. The penalty-only control isolates the latter by using the
positive-bias penalty weight without the learned assignment preferences.

\subsection{Does the bias improve final routes on new graphs?}
\label{sec:results-independent}

\paragraph{Improvement over the starting routes.}
On the 96 independent graphs, guided SA with $\alpha=0.25$ reduced
mean travel cost from $12.998$ to $12.756$. It improved the neural
starting solution on 89 graphs. Guided SA with $\alpha=0$ also improved
the starting solution on 87 graphs. To estimate the additional benefit
of the bias, we compared the two searches directly on each graph.

\paragraph{Primary comparison.}
Both searches started from the same routes and used the same refinement
budget. For each graph, we averaged the five solver runs per method
before comparing them. This gave 96 paired observations. We measured
each method's percentage gap from a common heuristic reference, the
better of two direct PyVRP runs on that graph. A smaller gap means
a lower travel cost on the same graph.

\begin{table}[htbp]
\centering\footnotesize\setlength{\tabcolsep}{3pt}
\caption{Guided SA on new graphs, $\alpha=0.25$ minus $\alpha=0$.
Negative differences favor the bias. Gap differences are in percentage
points and cost differences are in continuous Euclidean distance units.
Each size group contains 32 graphs with $n$ customers each.}
\label{tab:fresh-primary}
\begin{tabular*}{\linewidth}{@{\extracolsep{\fill}}ccrrrr@{}}
\toprule
$n$ & Graphs & $\Delta$ gap & 95\% CI & $\Delta$ cost & 95\% CI\\
\midrule
20 & 32 & $-0.160$ & $[-0.576,0.201]$ & $-0.0125$ & $[-0.0399,0.0095]$\\
50 & 32 & $-0.192$ & $[-0.575,0.099]$ & $-0.0190$ & $[-0.0564,0.0110]$\\
100 & 32 & $-0.042$ & $[-0.139,0.047]$ & $-0.0061$ & $[-0.0203,0.0075]$\\
\midrule
All & 96 & $-0.131$ & $[-0.321,0.032]$ & $-0.0125$ & $[-0.0285,0.0013]$\\
\bottomrule
\end{tabular*}
\end{table}

The mean gap fell from $16.039\%$ to $15.908\%$, a difference of
$-0.131$ percentage points (Table~\ref{tab:fresh-primary}). We resampled
graphs within each size group so every bootstrap sample retained the
same mix of sizes. The 95\% CI $[-0.321,0.032]$ spans a reduction of
$0.321$ percentage points, no change, and a small increase of $0.032$
points. The mean travel cost difference was $-0.0125$ units
(95\% CI $[-0.0285,0.0013]$).

All three size groups favored the bias on average, although each
interval included zero. Across individual graphs, the biased search
gave lower mean cost on 38, the unbiased search on 30, and the two
tied within the recorded tolerance on 28. Under this budget, the
evidence establishes neither a reduction in final cost nor equivalence.
The comparison captures the combined effect of learned assignment
preferences and the change in capacity penalties.

\begin{table}[htbp]
\centering\footnotesize\setlength{\tabcolsep}{3pt}
\caption{Mean outcomes on 96 independent graphs. \emph{Improved} counts
graphs where mean cost fell below the neural starting cost. Each refinement
method uses five seeds per graph. Times include neural inference,
construction and refinement where applicable. Direct PyVRP solves
each instance independently once per requested budget.}
\label{tab:fresh-arms}
\begin{tabularx}{\linewidth}{@{}Xcrrrr@{}}
\toprule
Method & $\alpha$ & Cost & Gap (\%) & Time (s) & Improved\\
\midrule
Neural construction & -- & 12.998 & 18.106 & 3.262 & 0\\
SA, guided & 0 & 12.768 & 16.039 & 3.390 & 87\\
SA, guided & 0.25 & 12.756 & 15.908 & 3.398 & 89\\
SA, matched random & 0 & 12.685 & 15.227 & 3.395 & 93\\
SA, matched random & 0.25 & 12.685 & 15.231 & 3.400 & 93\\
Classical, five starts & 0 & 12.720 & 15.403 & 3.640 & 93\\
SA + classical polish & 0.25 & 12.704 & 15.290 & 3.665 & 93\\
Direct PyVRP (1 s) & -- & 10.874 & 0.443 & 1.039 & --\\
Direct PyVRP (3 s) & -- & 10.806 & 0.001 & 3.042 & --\\
\bottomrule
\end{tabularx}
\end{table}

\paragraph{Which neighborhoods should the search try first?}
The following comparisons are exploratory, with no adjustment for
multiple comparisons. Both matched-random SA variants achieved lower
mean costs than guided SA (Table~\ref{tab:fresh-arms}). The gap for
guided ranking exceeded that for matched-random ranking by $0.812$
percentage points at $\alpha=0$ (95\% CI $[0.400,1.225]$) and by
$0.677$ points at $\alpha=0.25$ (95\% CI $[0.266,1.083]$). Guided ranking prioritizes customers whose predicted fit to the
two routes is similar. Matched-random ranking changes the order of
proposals within the same eligible pool. Predictions help form that
pool in both cases.

\paragraph{Comparison with classical search.}
Five-start guided classical search achieved a lower mean gap than
biased guided SA. The difference (biased SA minus classical search)
was $0.505$ percentage points (95\% CI $[0.255,0.766]$). Running biased
SA before classical polishing gave an estimated difference of
$-0.113$ points relative to classical search alone. The interval
$[-0.287,0.046]$ leaves the benefit of this extra step uncertain.
At both requested budgets, direct PyVRP achieved lower mean costs and
shorter observed mean runtimes than any of the refinement methods.

\subsection{How do repair and reconstruction affect the result?}
\label{sec:results-repair}

Proposition~\ref{prop:capacity-exactness} guarantees that a global
QUBO minimum satisfies the capacity limits and incurs zero slack
penalty. SA can return higher-energy states. We therefore examined
the samples at each stage of refinement on the fixed development
neighborhoods (Table~\ref{tab:repair-diagnostics}).

\begin{table}[htbp]
\centering\footnotesize\setlength{\tabcolsep}{4pt}
\caption{Development diagnostics for 96 neighborhoods, five seeds and
eight SA samples per seed, giving 3,840 samples per setting. The two
cost gains are averages over different eligible subsets.}
\label{tab:repair-diagnostics}
\begin{tabularx}{\linewidth}{@{}Xrr@{}}
\toprule
Diagnostic & $\alpha=0$ & $\alpha=0.25$\\
\midrule
Capacity-feasible assignment (\%) & 52.86 & 54.01\\
Full QUBO/slack feasible (\%) & 23.07 & 23.18\\
Assignment changed by repair (\%) & 27.79 & 26.77\\
Repair fails (\%) & 19.35 & 19.22\\
Rescoring gain (cost) & 0.0975 & 0.1155\\
Raw-to-repaired gain (cost) & 0.0537 & 0.0602\\
\bottomrule
\end{tabularx}
\end{table}

\paragraph{Recovering feasible assignments.}
With $\alpha=0.25$, $54.01\%$ of sampled assignments respected both
vehicle capacities. For a full QUBO state to be feasible, its slack
bits must also encode the unused capacity correctly. Only $23.18\%$
of samples met both conditions. Repair changed $26.77\%$ of assignments.
After repair, approximately $80.78\%$ of retained samples yielded a
feasible assignment and repair failed for $19.22\%$.

\paragraph{Choosing among feasible candidates.}
Once we rebuild the routes, we can compare candidates by actual travel
cost. With bias, the mean gain from selecting the best reconstructed
candidate was $0.1155$ cost units, compared with $0.0602$ for the
change from raw to repaired assignments. The two averages cover
different subsets of candidates, so they cannot be added. Rescoring
can change which candidate wins, even when another sample has lower
QUBO energy. We check feasibility again before acceptance and keep the
current routes whenever no feasible candidate improves their cost.

%% file: sections/07_discussion.tex
\section{Discussion}
\label{sec:discussion}

\paragraph{The value of learned predictions.}
Our results show that diffusion-based membership
predictions can improve how a QUBO objective
ranks local customer assignments. The improvement
in rank correlation suggests that learned
structural information can help the objective
reflect actual route costs. However, comparisons
with alternative priors, particularly
geometry-based predictions, show that the
additional value of diffusion guidance is not
yet clear. Developing better ways to combine
learned predictions with routing costs remains
an important research direction.

\paragraph{From QUBO solutions to better routes.}
An important finding is that better QUBO scores
do not always lead to better final routes.
The QUBO decides which customers belong to
each route, while the reconstruction procedure
determines their visiting order. These two
decisions are closely related, but optimizing
one does not guarantee improvement in the other.
Our experiments also show that feasibility
repair and true-cost rescoring can change
which candidates are ultimately selected.

The independent experiments show a small
average cost improvement from the learned bias,
but the confidence interval includes zero.
The results therefore support improved
objective ranking on the development problems,
rather than a confirmed improvement in final
routing performance.

\paragraph{Capacity guarantees and solver behavior.}
Proposition~\ref{prop:capacity-exactness} establishes that the bias-dependent
penalty preserves capacity feasibility at the global QUBO minimum.
However, the sufficient penalty bound may introduce large coefficient
scales, and the sampling diagnostics in Section~\ref{sec:results-repair}
show that approximate optimization still produces infeasible states.
Tighter penalty bounds or feasibility-preserving optimization strategies
could reduce reliance on repair and improve practical solver behavior.

\paragraph{Practical performance and future work.}
Classical comparisons provide an important
reference for the proposed method. In particular,
PyVRP achieves better route costs and lower
observed execution times in the independent
tests. Our approach is currently best understood
as a local optimization method rather than a
replacement for established CVRP solvers.

One promising direction is to train the QUBO
coefficients using the actual costs obtained
after route reconstruction. This could bring
the learned objective closer to the final
routing objective. Other directions include
improving neighborhood selection, reducing
the number of capacity-slack variables, and
combining the proposed refinement method with
strong classical routing algorithms.

Future experiments should also consider
larger benchmark instances, different
problem distributions, and independently
trained prediction models. These tests would
help establish how well the approach generalizes
beyond the current experimental setting.
Experiments on quantum hardware are also needed
to determine whether the same results hold under
hardware-specific noise, connectivity, and sampling
constraints.

%% file: sections/08_conclusion.tex
\section{Conclusion}
\label{sec:conclusion}

We presented a diffusion-guided QUBO framework
for improving customer assignments between
existing vehicle routes. The method combines
learned route-membership predictions with
capacity constraints and a solver-independent
workflow for feasibility repair, route
reconstruction, and cost-based acceptance.

Our experiments show that learned guidance
improves the agreement between QUBO scores
and actual routing costs on the development
problems. Independent testing also reveals
the challenges of translating better
assignment rankings into consistent
improvements in final route quality.

The proposed formulation and evaluation
framework provide a basis for further research
on learning-guided routing optimization.
Future work will focus on objectives that
better reflect reconstructed route costs,
improved neighborhood selection, and
integration with established routing solvers.

%% file: appendix/01_algebra_and_model.tex
\section{Coefficient Algebra and Correctness Checks}
\label{app:algebra}
Write a generalized bias as
\begin{equation}
B(y)=\sum_i[y_i\ell_{ia}+(1-y_i)\ell_{ib}]
          +\sum_{i<j}w_{ij}t_{ij}(y).
\end{equation}
In probability mode, $\ell_{ir}=s(1-a_{ir})$ and
$w_{ij}=s(1-2p_{u_i,u_j})$. In confidence mode,
$\ell_{ir}=s(1-a_{ir})|2a_{ir}-1|$ and
$w_{ij}=s(1-2p_{u_i,u_j})|2p_{u_i,u_j}-1|$.
Expanding $t_{ij}$ yields
\begin{align}
\Delta\kappa&=\alpha\left(\sum_i\ell_{ib}+\sum_{i<j}w_{ij}\right),\\
\Delta h_i&=\alpha\left(\ell_{ia}-\ell_{ib}
                         -\sum_{j\ne i}w_{\min(i,j),\max(i,j)}\right),\\
\Delta J_{ij}&=2\alpha w_{ij}.
\end{align}
The extra objective-range bound is
$\alpha[\sum_i|\ell_{ia}-\ell_{ib}|+\sum_{i<j}|w_{ij}|]$.
For any squared linear constraint $A(\sum_k c_kz_k-b)^2$, binary
idempotence $z_k^2=z_k$ gives constant $Ab^2$, linear coefficient
$A(c_k^2-2bc_k)$ and upper-triangle pair coefficient $2Ac_kc_l$.
These expansions specify all assignment, slack and constant terms without
the symmetric-matrix factor-of-two ambiguity.

The capped slack construction covers every integer from zero to $H$:
the uncapped powers span $0$ through $2^{b-1}-1$, and adding the final
weight extends coverage to $H$ without a gap. Equal sums can have several
bit representations. Ground-state feasibility requires an existing
feasible assignment, nonnegative representable slack and the stated
default dominance bound. User-specified smaller penalties or nonintegral
demands are outside that argument. Low-energy finite samples can still
violate either assignment capacities or the slack equalities.

The exhaustive audit contains 30 exchange settings across five toy cases
and six reorder settings. The exchange cases include both capacities
binding, empty fixed sets, zero demands, nonbinding constraints and active
zero slack. Both bias modes and alpha values 0, 0.5 and 4 are tested.
The independent formula includes every slack bit and the energy constant;
the audit tolerance is $10^{-7}$. Development minimized-slack energy checks
use $10^{-6}$. The reorder audit enumerates all $2^9$ states for three
customers and checks the valid-order path objective separately. It is not
a universal theorem for arbitrary nonmetric costs or custom penalties.

A separate four-customer reorder diagnostic enumerates all 24 orders.
With a perfect within-route membership oracle, the added ordering bias has
only floating-point variation, below $10^{-9}$, although true path length
varies from 3.309508 to 4.702943 in that illustrative instance. This here is an
analytical counterexample to treating membership as visiting-order
information.

%% file: appendix/appendix_neural_prior_revised.tex
% Appendix A.1--A.2: neural model configuration and inference details.
% The older duplicated A.1--A.2 descriptions were removed from
% 01_algebra_and_model.tex.

\subsection{Frozen Neural Configuration}
\label{app:frozen-neural}

The membership-score matrix and the initial construction policy are produced
by separate pretrained models. The  checkpoint configuration
for each instance size is summarized in
Table~\ref{tab:frozen-neural-config}. The epoch counts are configured
training ceilings, not verified completed epochs; all evaluations use
16 construction starts. No neural model is trained or fine-tuned in
the present experimental evaluation.

\begin{table}[tbp]
\centering
\footnotesize
\setlength{\tabcolsep}{5pt}
\caption{Checked configuration of the archived neural checkpoints.
``Train starts'' refers to policy training, whereas inference uses
16 starts for every instance size. Epoch caps are configured limits,
not measured completed training.}
\label{tab:frozen-neural-config}
\begin{tabular}{@{}rrrrrr@{}}
\toprule
$n$ & Denoiser width & Denoiser layers & Policy width
    & Train starts & Epoch cap\\
\midrule
20  & 192 & 8 & 128 &  8 & 15\\
50  & 192 & 8 & 128 &  8 &  8\\
100 & 192 & 8 & 128 & 16 &  6\\
\bottomrule
\end{tabular}
\end{table}

\paragraph{Membership denoiser.}
The model uses a five-layer, eight-head graph-attention (GAT) node
encoder and an eight-layer graph denoiser of width 192. Training uses
a 700-step discrete corruption schedule, with configured flip
probabilities between $10^{-4}$ and $0.02$. Corruption is applied
symmetrically to off-diagonal membership entries and preserves a zero
diagonal. The clean-pair prediction loss is weighted binary cross
entropy, with the positive-class weight for each batch given by
\begin{equation}
  w_+=\left(\frac{N_-}{\max(N_+,1)}\right)^{1/2},
  \label{eq:denoiser-pos-weight}
\end{equation}
where $N_+$ and $N_-$ count positive and negative training pairs in
the batch. Training timesteps are sampled uniformly. This weighting
addresses class imbalance but does not, by itself, calibrate the
predicted membership scores.

\paragraph{Constructive routing policy.}
A global Transformer encodes customer geometry, normalized demand and
depot identity. A local Transformer uses global embeddings and a
membership mask obtained by thresholding at $0.5$. Both Transformers
have five layers, eight attention heads, width 128, and feed-forward
width 512. Learned feature-wise gates combine their outputs. A
representative fusion operation is
\begin{equation}
 \begin{aligned}
 g_i &= \sigma\!\left(\operatorname{MLP}
        [h_i^g,h_i^l,|h_i^l-h_i^g|]\right),\\
 \widetilde h_i &= h_i^g+g_i\odot(h_i^l-h_i^g),
 \end{aligned}
 \label{eq:policy-fusion}
\end{equation}
followed by the implemented residual feed-forward and normalization
block. The local branch restricts structural attention without
removing the global feasible-action channel.

A capacity-aware dual-pointer decoder combines global and local
attention, context information and a geometric savings preference.
Visited-customer and capacity masks restrict feasible actions; a depot
action starts a new route. Policy training uses a POMO-style
multi-start baseline. For $S$ starts, with solution $R_s$ and route
cost $C_s$, the recorded policy objective is
\begin{equation}
 \begin{aligned}
 \mathcal{L}_{\mathrm{policy}}
   &=\frac{1}{S}\sum_{s=1}^{S}
      \operatorname{stopgrad}(C_s-\overline C)
      \log\pi_\psi(R_s\mid G,P),\\
 \overline C&=\frac{1}{S}\sum_{s=1}^{S} C_s.
 \end{aligned}
 \label{eq:constructive-policy-loss}
\end{equation}
At evaluation time, 16 greedy initial-customer starts are decoded and
the feasible solution with the lowest continuous Euclidean travel
cost is retained. This policy is the source of the initial solution
$R_0$ used by the local-refinement experiments.

\subsection{Route-Membership Score Inference}
\label{app:membership-score-inference}

The membership-score matrix is generated by a frozen graph-conditioned discrete
membership denoiser. The procedure begins with a symmetrically
corrupted binary customer-membership matrix. A pretrained graph
attention node encoder and conditional graph denoiser predict logits
for clean pair labels. The implementation uses a skipped reverse
posterior mixture over the two possible clean binary states to form
updated pair scores. After 50 denoising steps, it returns the
symmetric matrix $P$, with zero diagonal, that is passed to the
construction policy and to the local QUBO formulation.

The implemented sampler specifies the inference rule
used in the experiments; the model follows the general idea of
learned route membership in CMD~\cite{wang2026cmd}.

Because the denoiser is trained on membership labels instead of
reconstructed route costs, its scores are treated as structural
preferences, not direct cost estimates. They are cached once for
each graph, held fixed across its refinement arms and assessed
separately for calibration in the development diagnostics.

\paragraph{Implementation conventions.}
The mathematical model indexes the depot by 0 and customers by
$1,\ldots,n$. The implementation instead uses zero-based customer
indices, omitting the depot from those customer arrays. Empty routes
are removed between refinement rounds. These conventions affect
indexing and route handling but not the mathematical definition of
$P$ or the QUBO assignment variables.

%% file: appendix/appendix_qubo_support_revised.tex
% Additional Appendix A subsections for the revised Section 4.
% Insert AFTER appendix_neural_prior_revised.tex within the existing
% Appendix A. Keep the existing coefficient algebra and correctness
% checks at the start of Appendix A; this file does not replace them.
%
% Needs amsmath/amssymb. Does not add any new experimental results.

\subsection{Supplementary QUBO Formulation Details}
\label{app:qubo-support}

\paragraph{Equivalent capacity equality.}
The route-$b$ constraint in Eq.~\eqref{eq:exchange-loads} can be
rearranged without changing its meaning:
\begin{equation}
 \sum_{i=1}^{m}q_{u_i}y_i-u_b
 =f_b+\sum_{i=1}^{m}q_{u_i}-Q.
 \label{eq:route-b-equivalent-equality}
\end{equation}
This is the equivalent representation used by the implementation.
The slack variables are chosen so that the corresponding equality
residual is zero when the assignment meets capacity.

\paragraph{Slack encoding and feasibility.}
For a retained route constraint with integer upper bound $H>0$, the
capped weights in Eq.~\eqref{eq:capped-slack-weights} represent all
integer values between zero and $H$. The uncapped powers of two
represent the integers $0$ through $2^{b-1}-1$, and adding the last
weight extends coverage through $H$. Some totals may have more than
one binary representation. With $H=0$, the only feasible slack is
zero and no slack bit is needed. If a route can never exceed its
capacity, its constraint is excluded from the QUBO.

Proposition~\ref{prop:capacity-exactness} establishes exactness for the
integral slack encoding when the default penalty in
Eq.~\eqref{eq:penalty-bound} is used. Choosing a penalty below the
sufficient bound or using nonintegral demands can remove the stated
guarantee. Moreover, a
finite-energy sample can have feasible route loads but incorrect
slack bits, or can violate route capacities and need repair.

\paragraph{Flat-score and penalty-only controls.}
In probability mode, choosing $p_{ij}=1/2$ for all distinct customer
pairs gives $a_{ir}=1/2$ and $w_{ij}=0$ for every pair. It follows
that
\begin{equation}
 B(y;P_{\mathrm{flat}})=\frac{sm}{2},
 \label{eq:flat-score-constant}
\end{equation}
which is independent of $y$. The flat-score baseline therefore changes the
energy only by a constant and does not change the assignment ranking
or widen the penalty bound. The separate penalty-only control uses
the unbiased assignment score with the penalty weight from the
positive-bias setting. This helps distinguish a change in solver
behavior caused by the penalty scale from an effect of learned
assignment preferences.

\paragraph{Coefficient scales.}
The geometric insertion sum has $m$ terms, whereas the learned
pairwise preference includes up to $m(m-1)/2$ terms. In the
implemented geometric surrogate, the dispersion weights are
normalized by $\max(m-1,1)$; no matching normalization is applied
to the learned pair coefficients. Accordingly, their relative scales
can vary with neighborhood size. The full QUBO also contains
densely coupled assignment and slack bits when capacity penalties
are active.

\subsection{Supporting Route-Reordering Operator}
\label{app:reorder}

The main QUBO optimizes which route receives each movable customer.
A separate, supporting QUBO can instead optimize visiting order
within a selected route segment. For a segment of $k$ customers,
let $x_{ip}=1$ if customer $i$ is placed at position $p$ and
$x_{ip}=0$ otherwise, for $i,p\in\{1,\ldots,k\}$.
The segment path length, including its two boundary connections,
can be written as a quadratic function of these $k^2$ variables.
To enforce that every customer occupies one position and every
position contains one customer, the formulation uses one-hot
penalties:
\begin{equation}
 A_x\sum_{i=1}^{k}\left(\sum_{p=1}^{k}x_{ip}-1\right)^2
 +A_x\sum_{p=1}^{k}\left(\sum_{i=1}^{k}x_{ip}-1\right)^2.
 \label{eq:reorder-onehot-penalties}
\end{equation}
On valid permutations, the unbiased objective equals the exact
segment path cost. Held--Karp dynamic programming~\cite{held1962dynamic} provides an exact
ordering reference.

For invalid sampled states, the implemented repair uses a subset
dynamic program that first maximizes agreement with the sampled
bits and then minimizes path cost. An optional transition bias uses
route-membership scores as a proxy for consecutive visits. This is
inherently limited: customers already known to share one route have
identical membership relationships under a perfect oracle, but can
still have very different visiting orders.

The correctness checks for this supporting operator are reported in
the existing Appendix A. The independent experimental
comparison in the main text concerns two-route exchange, not the
reordering QUBO.

%% file: appendix/02_secondary_results.tex
\section{Additional Experimental Diagnostics}
\label{app:diagnostics}
\subsection{Calibration}
\label{app:calibration}
\begin{table}[H]
\centering\small
\caption{Actual diffusion scores on the 24-graph development subset, eight
graphs per size. Metrics use off-diagonal unordered customer pairs,
then equal graph weights. Labels are heuristic-reference route membership.
ECE uses ten fixed-width probability bins; one cached membership-score
matrix per graph, not five independently sampled matrices.}
\label{tab:calibration}\input{\paperroot tables/calibration.tex}
\end{table}
\begin{figure}[H]
\centering\includegraphics[width=.72\linewidth]{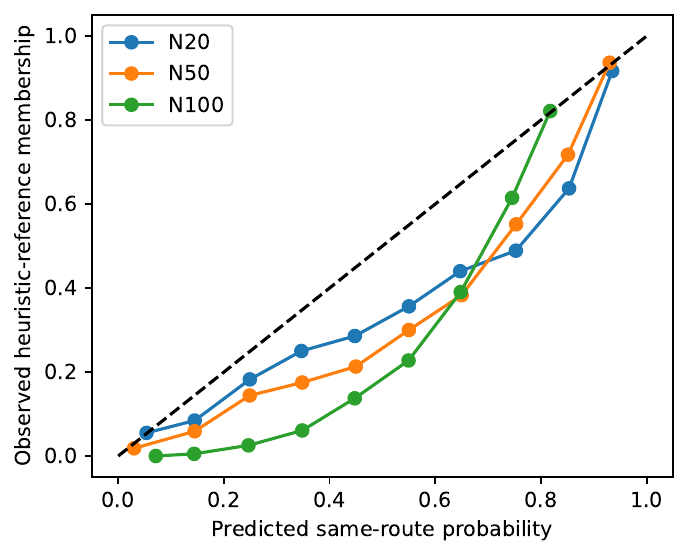}
\caption{Development reliability diagram for eight graphs per size.
Within each displayed bin, predictions and heuristic-reference membership
frequencies are weighted by the numbers of customer pairs. The ECE table
instead averages graph-level ECE, so these plotting and summary weights
are explicitly different. This is not calibration against a unique
certified-optimum partition.}
\label{fig:calibration}
\end{figure}

\subsection{Fixed-subproblem solver diagnostics}
\label{app:fixed}
\begin{table}[H]
\centering\small\setlength{\tabcolsep}{4pt}
\caption{Development fixed-subproblem controls: 24 graphs, 96 exchanges,
five solver seeds. Each classical restart count is kept separate.
Reference hit means the retained cost reaches or beats the best
enumerated reconstructed assignment; it is not a global optimality hit.
Times are observed proposal elapsed measurements. For the timed SA/random
controls, a 25\,ms sampling cap precedes reconstruction, whereas the timed
classical cap includes reconstruction; these are not equal total budgets.}
\label{tab:fixed}\input{\paperroot tables/fixed_solvers.tex}
\end{table}
The fixed-count uniform control reaches or beats the local reference in
64.79\% of retained outcomes, compared with 51.04\% for unbiased SA and
55.00\% for biased SA. Five-start classical search reaches 90.21\%.
These descriptive rates reinforce the need to account for reconstruction
and repair; they do not provide a new confirmatory or equal-runtime ranking.
Uniform fixed-count sampling draws eight bitstrings per setting and uses
the shared capacity repair and route reconstruction. Timed uniform sampling can
generate many more states but retains at most eight energy-ranked states.
The observed counts are not equivalent to common full-objective
evaluations: SA flip-energy updates and classical reconstructed-assignment
cache evaluations measure different work.
Unmeasured development random/timed build time is not imputed as zero.
These diagnostics complement the full fresh time/quality comparison,
rather than establishing exact runtime-matched superiority.

\subsection{Selected objective-to-route counterexample}
\label{app:counterexample}
\begin{figure}[tbp]
\centering\includegraphics[width=.96\linewidth]{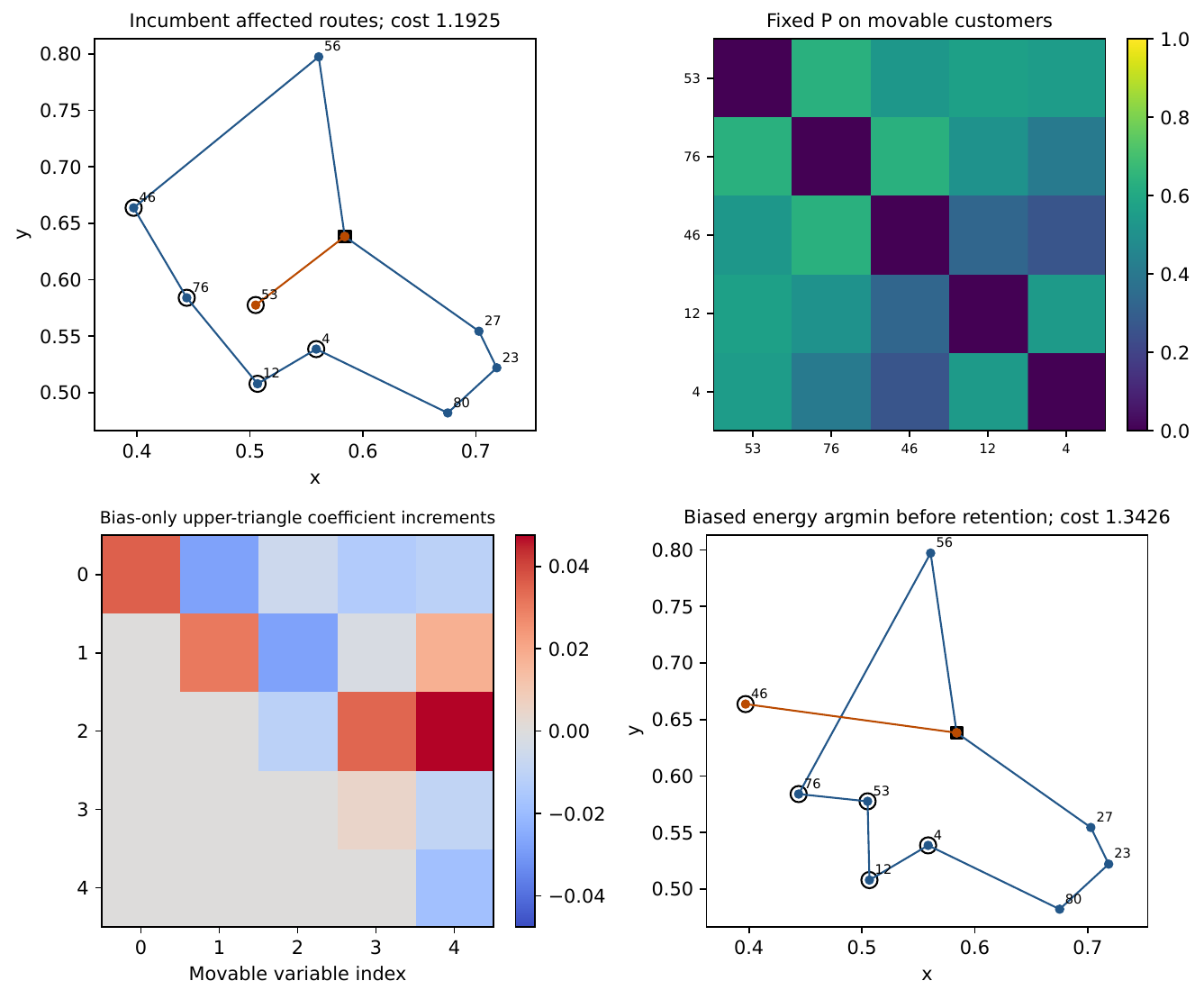}
\caption{Hand-selected development counterexample, not a representative
success: graph \texttt{cvrp100\_15783}, neighborhood \texttt{\#3} from the
frozen s7799 panel. Circled customers are movable; other plotted customers
retain membership. The heatmap is fixed $P$, and the coefficient panel
shows bias-only assignment increments, excluding penalty widening.
The 32 feasible assignments are enumerated, with no solver seed. The
biased argmin is reconstructed before applying the strict-improvement
acceptance rule; full
customer IDs, assignments, costs and capacity are in the figure manifest.}
\label{fig:worked}
\end{figure}
\begin{figure}[tbp]
\centering\includegraphics[width=.96\linewidth]{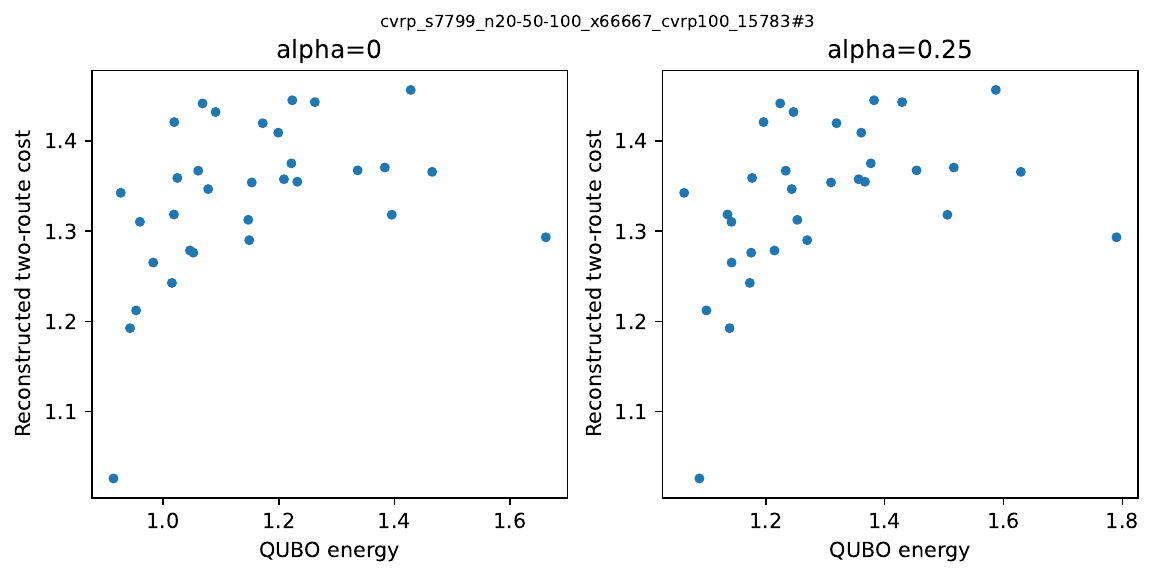}
\caption{Energy versus reconstructed two-route length for the same selected
development counterexample as Fig.~\ref{fig:worked}; 32 feasible assignments
per panel, no stochastic solver. Lower is better on both axes. Bias changes
the energy ranking, while reconstructed costs depend on shared deterministic
nearest-neighbor/2-opt ordering. Energies from differently biased objectives
are not directly comparable routing improvements.}
\label{fig:fidelity}
\end{figure}

%% file: tables/calibration.tex
% Generated by paper/scripts/build_assets.py; do not edit numbers.
\begin{tabular}{@{}lrrrr@{}}
\toprule
$n$ & Mean score & Reference prevalence & Brier & ECE\\
\midrule
20 & 0.3318 & 0.2461 & 0.1450 & 0.1170\\
50 & 0.2310 & 0.1503 & 0.0947 & 0.0821\\
100 & 0.2690 & 0.0928 & 0.0953 & 0.1771\\
\bottomrule
\end{tabular}

%% file: tables/fixed_solvers.tex
% Generated by paper/scripts/build_assets.py; do not edit numbers.
\begin{tabular}{@{}lrrrr@{}}
\toprule
Method / effort & Hit (\%) & Excess cost & Time (s) & Kept / starts\\
\midrule
Classical, one start & 78.12 & 0.0294 & 0.0213 & 1.0\\
Classical, five starts & 90.21 & 0.0084 & 0.0940 & 5.0\\
SA, alpha zero & 51.04 & 0.0461 & 0.0542 & 8.0\\
SA, positive alpha & 55.00 & 0.0445 & 0.0561 & 8.0\\
Uniform, eight samples & 64.79 & 0.0400 & 0.0305 & 8.0\\
SA, 25 ms sampling & 49.17 & 0.0438 & 0.0757 & 8.0\\
Uniform, 25 ms sampling & 53.33 & 0.0452 & 0.0708 & 8.0\\
Classical, 25 ms search & 81.46 & 0.0229 & 0.0489 & 10.9\\
\bottomrule
\end{tabular}